\documentclass[11pt]{article}

\PassOptionsToPackage{hyperfootnotes=false}{hyperref}
\usepackage[preprint]{acl}

\usepackage{times}
\usepackage{latexsym}

\usepackage[T1]{fontenc}

\usepackage[utf8]{inputenc}

\usepackage{microtype}

\usepackage{graphicx}
\usepackage{stfloats}
\usepackage{placeins}
\usepackage{flushend}
\usepackage{booktabs,multirow}

\title{CacheUp: Incremental Cache Transfer \\ When Hybrid Language Models Take Turns}

\newcommand{\affmark}[1]{\textsuperscript{\normalfont #1}}
\author{%
  \begin{tabular}[b]{@{}c@{\quad}c@{\quad}c@{\quad}c@{}}
    \textbf{Yuanze Xu}\affmark{1,2}\thanks{Work done during internship at Microsoft Research Asia.} &
    \textbf{Hao Qiu}\affmark{3} &
    \textbf{Tianzhu Ye}\affmark{1} &
    \textbf{Xiangxiang Dai}\affmark{4}\\
    \textbf{Dongfang Zhao}\affmark{2} &
    \textbf{Yuhang Yao}\affmark{5} &
    \textbf{Xutong Liu}\affmark{2}\thanks{Corresponding authors.} &
    \textbf{Furu Wei}\affmark{1}\footnotemark[2]
  \end{tabular}\\[5pt]
  \normalfont
  \begin{tabular}[t]{@{}c@{}}
    \affmark{1}\,Microsoft Research\qquad
    \affmark{2}\,University of Washington\\[-2pt]
    \affmark{3}\,National University of Singapore\\[-2pt]
    \affmark{4}\,The Chinese University of Hong Kong\qquad
    \affmark{5}\,Carnegie Mellon University
  \end{tabular}%
}

\hypersetup{
  pdftitle={CacheUp: Incremental Cache Transfer When Hybrid Language Models Take Turns},
  pdfauthor={Yuanze Xu, Hao Qiu, Tianzhu Ye, Xiangxiang Dai,
             Dongfang Zhao, Yuhang Yao, Xutong Liu, Furu Wei}
}

\begin{document}
\maketitle
\begin{abstract}
\frenchspacing\looseness=-1%

When language models take turns in a dialogue, each typically reprocesses the turns it missed.
This incremental prefill delays the first token after each switch.
In hybrid models, catching up requires appending keys and values in full attention layers and updating a fixed-size state in each recurrent layer.
We introduce CacheUp, which lets the returning model update its cache from its partner's activations without a full forward pass over the missed turns.
In Gated DeltaNet layers, the returning model advances its own state by running its recurrence on translated inputs.
In full attention layers, we find that the linear maps commonly used to transfer keys and values can shrink key norms and shift attention away from transferred tokens.
CacheUp restores key norms per head and sharpens attention within long, repetitive segments.
Across three Qwen3.5 pairs and three task groups, CacheUp trails incremental prefill by 1.44 points on average, outperforming all cache transfer baselines.
When a larger Qwen3.5 model takes over from a smaller one, CacheUp achieves a $5.13$--$11.80\times$ speedup in time to first token over incremental prefill on 32K-token histories with 4K or 16K missing tokens.
\end{abstract}

\section{Introduction}
\label{sec:intro}
\begin{figure*}[t]
  \centering
  \includegraphics[width=\textwidth]{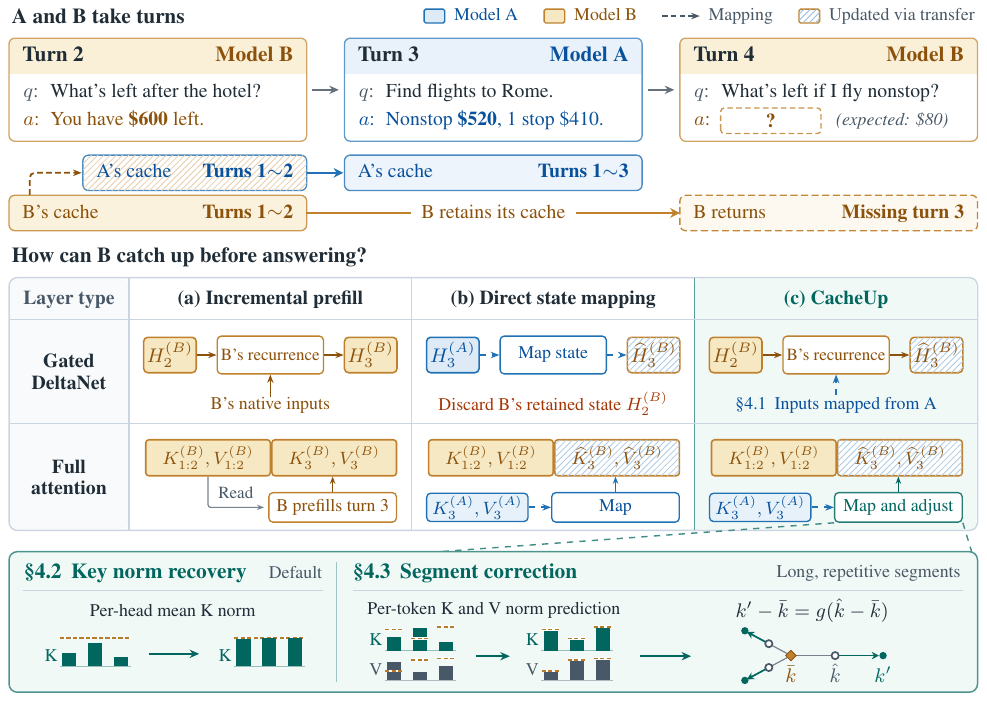}
  \caption{\textbf{Cache transfer between hybrid models.}
  In turn~4, $B$ needs the remaining budget from its cached history and the nonstop fare from the turn it missed.
  Incremental prefill (a) runs $B$ on turn~3.
  Direct state mapping (b) replaces $B$'s recurrent state with a mapped state from $A$.
  CacheUp (c) advances $B$'s own state with mapped inputs and calibrates mapped keys in full attention layers.
  Cache subscripts index turns.
  Bars show norms in one head and dashed lines mark target norms.}
  \label{fig:multiturn-setting}
\end{figure*}

Cross-model key--value (KV) cache transfer enables a language model to reuse computation performed by another model by translating cached keys and values across models \citep{heo2026crossmodel}.
In multi-turn dialogues, a system may route requests to different models to reduce inference costs or draw on their complementary strengths \citep{ong2025routellm,yang2026twinrouterbench}.
For example, a travel assistant may delegate a flight search to a specialist model (Figure~\ref{fig:multiturn-setting}).
When the assistant returns to answer ``What's left if I fly nonstop?'', it needs both the remaining budget it calculated earlier and the nonstop fare from the search results.
The returning model retains its own cache but lacks the entries for the turns it missed.
Processing these missing tokens through its own backbone, a process we call \emph{incremental prefill}, increases the time to first token (TTFT) at each handoff \citep{qiu2026shadowprefill}.

To reduce this overhead, Cross-Model \citep{heo2026crossmodel} learns linear mappings between KV caches using closed-form ridge regression.
KV-Lingo \citep{castin2026kvlingo} refines these mappings through self-distillation and supports incremental cache transfer between attention-only models by translating only the turns a returning model missed.
Hybrid language models, however, interleave full attention with recurrent layers such as Gated DeltaNet \citep{yang2025gated}.
Beyond token-level KV caches, these models maintain fixed-size recurrent states that summarize the preceding context. For a single handoff, LatentPort and Hybrid State Transfer (HST) initialize the receiver's recurrent states from those of the source model \citep{villani2026latentport,cai2026beyond}.
Repeated handoffs pose a distinct challenge. In recurrent layers, the effect of the missed turns depends on the receiver's retained state.
Direct state mapping overwrites that state (Figure~\ref{fig:multiturn-setting}b), which could cause the travel assistant to forget the user's remaining budget.
In full attention layers, mapped keys compete with retained keys for attention.
We find that mapped keys tend to have smaller norms than their native counterparts.
This can shift attention away from the missed turns, making it harder for the assistant to retrieve the nonstop fare.
At the next handoff, the receiver becomes the source, so errors in its cache can propagate to the other model.
This raises a fundamental question:

\emph{How can hybrid language models reduce handoff latency while preserving task performance across repeated switches?}

We introduce CacheUp, a method for incremental cache transfer between two frozen hybrid models that may differ in depth and recurrent head count.
At each handoff, CacheUp uses the partner's activations to incorporate the missed turns without running the returning model's full backbone on them (Figure~\ref{fig:multiturn-setting}).
In Gated DeltaNet layers, the returning model advances its retained state by applying its own recurrence to translated inputs.
In full attention layers, CacheUp calibrates translated keys to compete with retained keys and sharpens attention within long, repetitive segments.

\paragraph{Contributions.}
\begin{itemize}
  \setlength{\rightskip}{0pt plus 2em}
  \item \textbf{Challenges in repeated handoffs.}
  In Gated DeltaNet layers, we show that the effect of the missed turns depends on the receiver's retained state, which direct state mapping overwrites.
  In full attention layers, we find that keys transferred via linear maps tend to have smaller norms than their native counterparts.
  This can shift attention away from the missed turns.

  \item \textbf{Incremental cache transfer for hybrid models.}
  We propose CacheUp, which uses translated inputs to advance the receiver's retained state in Gated DeltaNet layers (Section~\ref{sec:gdn-transfer}).
  In full attention layers, CacheUp restores key norms per head (Section~\ref{sec:key-norm-recovery}) and sharpens attention within long, repetitive segments (Section~\ref{sec:segment-correction}).

  \item \textbf{Evaluation across architectures.}
  On Qwen3.5, CacheUp trails incremental prefill by 1.44 points on average and achieves an $11.80\times$ TTFT speedup on 4B~$\to$~27B with 16K tokens missing (Table~\ref{tab:efficiency}).
  Its performance remains stable across repeated handoffs and different switching frequencies.
  CacheUp's KV transfer strategy also generalizes to attention-only models (Section~\ref{sec:attention-only}).
\end{itemize}
\section{Related Work}
\label{sec:related-work}

Cache-to-Cache \citep{fu2026cachetocache} fuses two models' KV caches for the same input.
DroidSpeak \citep{liu2026droidspeak} shares KV pairs across fine-tuned variants and recomputes selected layers.
KV Prediction \citep{horton2024kvprediction} trains a smaller model and linear maps to predict a larger model's cache.

\paragraph{KV cache translation.}
Cache translators can use a shared latent space \citep{dery2026alignment} or token-level routing \citep{lee2026translation}.
\citet{heo2026crossmodel} fit separate linear maps for keys and values by ridge regression.
CacheLink \citep{qiu2026cachelink} learns joint corrections to mapped keys and values from the receiver's predictions.
KV-Lingo \citep{castin2026kvlingo} refines linear maps through self-distillation and translates only the KV pairs for missed turns.
We study how mapped keys compete with retained keys for attention.

\paragraph{Recurrent state transfer.}
LatentPort \citep{villani2026latentport} copies recurrent states and convolution histories with an optional learned correction.
HST \citep{cai2026beyond} handles different head counts with grouped affine maps.
Both studies evaluate a single handoff.
On Qwen3.5, CacheBridge \citep[Appendix~C]{qu2026cachebridge} maps each recurrent matrix along its key and value dimensions.

\paragraph{Concurrent work.}
For repeated handoffs in hybrid models, \citet{kvedaras2026hybrid} replay the receiver's recurrence for Kimi Delta Attention \citep{kimi2025linear} but copy a corrected source state for Gated DeltaNet.
In Gated DeltaNet layers, CacheUp translates convolution and gate inputs so the receiver can continue its own recurrence from its retained state.
\section{Problem Setting}
\label{sec:problem-setting}

We study cross-model cache transfer \citep{heo2026crossmodel} in multi-turn dialogue, with a focus on hybrid language models.
As illustrated in Figure~\ref{fig:multiturn-setting} (top), two models take turns responding to a user, each retaining its own cache while inactive. When a model resumes, our goal is to update its retained cache with the turns it missed without running its full backbone on those turns.

\paragraph{Hybrid model caches.}
Consider two frozen language models $A$ and $B$ that share a tokenizer but may differ in depth and recurrent head count.
Hybrid language models interleave full attention layers with recurrent layers such as Gated DeltaNet \citep{yang2025gated}.
Full attention layers maintain token-level key--value pairs, whereas recurrent layers maintain fixed-size states that summarize the preceding context.
Let $\mathcal A_m$ and $\mathcal R_m$ index the full attention and Gated DeltaNet layers of model $m\in\{A,B\}$.
We represent the cache of model $m$ covering the first $t$ dialogue tokens by its layer states \citep{villani2026latentport,cai2026beyond} and a local token count $n_t^m$,
\[
 C_t^m = \bigl(
   (K_\ell,V_\ell)_{\ell\in\mathcal A_m},
   (H_\ell,G_\ell)_{\ell\in\mathcal R_m},
   n_t^m
 \bigr).
\]
Here $\ell$ indexes layers. We omit $m$ and $t$ from the individual layer states.
Each model prefills its own system prompt to initialize $C_0^m$. We exclude system prompts from dialogue indices and counts.
Of the $t$ subsequent tokens, $n_t^m$ were prefilled or generated locally and $t-n_t^m$ came through transfer.
In each attention layer, $K_\ell$ and $V_\ell$ store one key and one value per token for each KV head.
Each recurrent layer stores a fixed-size matrix per head in $H_\ell$ and recent convolution inputs in a fixed-size buffer $G_\ell$.
A convolution of width $w$ uses the current input and the preceding $w-1$ inputs.
Attention-only models have $\mathcal R_m=\emptyset$.

\paragraph{Multi-turn handoffs.}
A fixed schedule assigns each dialogue turn to one of the two models.
Each model retains its cache while inactive and updates it upon resuming to incorporate only the turns it missed \citep{castin2026kvlingo,kvedaras2026hybrid}.
Consider an arbitrary handoff in which model $B$ takes over from model $A$ to answer a new query $q$.
Let $\tau_i$ denote the $i$-th dialogue token and $\tau_{1:L}=(\tau_1,\ldots,\tau_L)$ the $L$-token history preceding $q$.
The retained cache $C_s^B$ covers the first $s$ tokens ($0\le s<L$) and may reflect earlier transfers.
When $s=0$, $B$ has processed only its system prompt.
The missing segment $u=\tau_{s+1:L}$ consists of the remaining $d=L-s$ tokens, including queries and replies.

In Figure~\ref{fig:multiturn-setting} (top), $C_s^B$ covers the first two turns, including the user's remaining budget of \$600.
The request for flights to Rome and $A$'s reply in turn~3 form the missing segment $u$.
When $B$ returns in turn~4, $q$ asks how much would remain after paying for the nonstop flight.

As $A$ processes $u$, it records in $Z^A_{s+1:L}$ the token IDs, full attention keys and values, and inputs to each recurrent layer's convolution and gates.
The final cache alone need not retain these inputs.

\paragraph{Transfer objective.}
At each handoff, we compare two ways of updating the same retained cache~$C_s^B$.
\[
\begin{array}{rcl}
 C_L^{B,\mathrm{ref}} &=& F_B(C_s^B,u), \\[2pt]
 \widehat C_L^B &=& T_{A\to B}(C_s^B,Z^A_{s+1:L}).
\end{array}
\]
Incremental prefill $F_B$ computes the reference cache $C_L^{B,\mathrm{ref}}$ by running $B$'s backbone on $u$, increasing the local count by $d$.
We seek a transfer rule $T_{A\to B}$ that constructs $\widehat C_L^B$ from the receiver's retained cache $C_s^B$ and the features $Z^A_{s+1:L}$ recorded by $A$ over the missing segment.
It skips this backbone pass, so the local count remains $n_s^B$.
In both cases, $B$ processes $q$, generates its reply, and retains the resulting cache. The roles reverse at the next switch.

Over a dialogue, transfer and incremental prefill follow the same switching schedule but maintain separate caches.
Our objective is to approach the task performance of incremental prefill over the entire dialogue while reducing the time to first token at each handoff.

\paragraph{Challenges.}
Each time $B$ returns, it must incorporate the turns it missed while retaining access to earlier information, some of which may itself have come from previous transfers. This poses two challenges.

First, in Gated DeltaNet layers, the effect of $u$ depends on $B$'s retained state and convolution history.
Direct state mapping replaces both with estimates derived from $A$'s final cache, potentially discarding information that $B$ had already retained.
Such errors can propagate across repeated handoffs.

Second, in full attention layers, mapped keys compete with retained keys for attention.
A reduction in key norms after mapping can shift attention away from $u$.
When $u$ contains many similar entries, the attention it receives may also be spread across them, making the relevant entry harder to retrieve.
\section{Method}
\label{sec:method}

CacheUp uses $A$'s features $Z^A_{s+1:L}$ to update $B$'s retained cache without running $B$'s full backbone on the missing segment $u$ (Figure~\ref{fig:multiturn-setting}c).
In Gated DeltaNet layers, $B$ advances its retained state by applying its own recurrence to translated inputs (Section~\ref{sec:gdn-transfer}).
In full attention layers, we restore key norms to calibrate attention between retained and transferred tokens (Section~\ref{sec:key-norm-recovery}) and apply an additional correction to long, repetitive segments (Section~\ref{sec:segment-correction}).
Section~\ref{sec:cacheup-training} describes how we fit and refine the translation maps.
\subsection{Incremental Updates in Gated DeltaNet}
\label{sec:gdn-transfer}

\paragraph{Dependence on the retained state.}
For one Gated DeltaNet head, let $H_t$ be its $d_v\times d_k$ state after token $t$.
Given a key $k_t$, a value $v_t$, a decay gate $\alpha_t$, and an update gate $\beta_t$, the gated delta rule \citep{yang2025gated} gives
\begin{equation}
\begin{array}{rcl}
 H_t &=& H_{t-1}M_t + \beta_t v_t k_t^\top, \\[2pt]
 M_t &=& \alpha_t(I-\beta_t k_t k_t^\top).
\end{array}
\label{eq:gated-delta-setting}
\end{equation}
Fix the keys, values, and gates over $u$. Unrolling the recurrence gives
\begin{equation}
 H_L=H_s\Phi_u+U_u,\quad \Phi_u=M_{s+1}\cdots M_L,
\label{eq:segment-transition}
\end{equation}
where $U_u$ is the result of the same updates from zero.
The term $H_s\Phi_u$ captures the contribution of $B$'s retained state.
A map that uses only $A$'s final state must infer this contribution indirectly.
CacheUp preserves this dependence on $H_s$ by running $B$'s recurrence on translated inputs.

\begin{figure*}[!b]
  \centering
  \includegraphics[width=\textwidth,trim=0 9bp 0 3bp,clip]{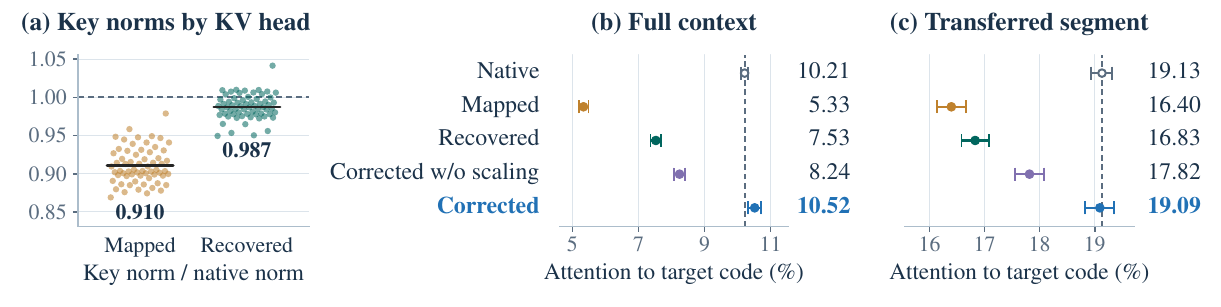}
  \caption[Key norms and attention on RecordLookup 4K.]{\textbf{Key norms and attention on RecordLookup 4K} (Qwen3.5-4B $\leftrightarrow$ 9B).
  Per-head recovery nearly restores key norms~(a).
  After segment correction, attention to the target code approaches native levels overall~(b) and within the transferred segment~(c).
  Black lines mark means and whiskers show 95\% bootstrap confidence intervals.}
  \label{fig:key-norm}
\end{figure*}

\paragraph{Translating recurrent inputs.}
The update also depends on $B$'s convolution history.
For the first $\min(d,w-1)$ tokens of $u$, the width-$w$ convolution still reads inputs from $B$'s buffer $G_\ell$.
We therefore translate the projections before convolution.
For each token and recurrent layer, $A$ records four vectors indexed by $\pi\in\{Q,K,V,\mathrm{gate}\}$.
The first three are the query, key, and value projections before convolution. The fourth concatenates the inputs to the decay and update gates.

For each receiver layer $\ell\in\mathcal R_B$, we select the layer in $\mathcal R_A$ with the highest mean regression $R^2$ across branches (Appendix~\ref{sec:app}).
We denote its branch-$\pi$ vector at token $t$ by $\bar z^\pi_{t,\ell}$ and predict the corresponding input to $B$ as
\[
 \widehat z^{\pi}_{t,\ell} = W^{\pi}_{\ell}\,\bar z^{\pi}_{t,\ell} + b^{\pi}_{\ell},
 \qquad s<t\le L.
\]
The weight matrix $W^\pi_\ell$ and bias $b^\pi_\ell$ define one map per layer and branch that predicts inputs for all receiver heads jointly.
Source layers can serve multiple receiver layers, allowing the models to differ in both depth and head count.
Since each recurrent layer in $B$ obtains its inputs directly from mapped features of $A$, it can update its state without computing the outputs of preceding layers in $B$.

Given these translated inputs, $B$ applies its own short convolution to the key and value projections and computes both gates.
It then advances $H_s$ through $u$ with Equation~\ref{eq:gated-delta-setting}.
Queries read the state but do not enter the update. Our optimized implementation skips these readouts and translates only the last $\min(d,w)$ query projections to refresh $G_\ell$, retaining any earlier inputs still in the window.

\subsection{Key Norm Recovery in Full Attention}
\label{sec:key-norm-recovery}

We fit separate affine maps for keys and values \citep{heo2026crossmodel,castin2026kvlingo}.
With rotary position embeddings \citep{su2024roformer}, we undo $A$'s key rotation before mapping and apply $B$'s rotation afterward to obtain~$\widetilde k_t$.

\paragraph{Competition with retained keys.}
Even a map with low reconstruction error can change how much attention $B$ pays to $u$.
To see why, fix a query $r$ in an attention head with key dimension $d_k$ and consider the attention weights $a_i$ and $a_j$ on a mapped key $\widetilde k_i$ and a retained key $k_j$, where $j\le s<i\le L$.
Cancelling their common softmax denominator gives
\[
 \frac{a_i}{a_j} = \exp\!\left(\frac{r^\top(\widetilde k_i-k_j)}{\sqrt{d_k}}\right).
\]
Suppose $\widetilde k_i=c k_i$ for the native key $k_i$ and $0<c<1$.
Shrinkage thus reduces the relative weight of a key with a positive logit and increases it for a negative logit.

\paragraph{Per-head norm recovery.}
On RecordLookup at 4K tokens (Appendix~\ref{sec:record-origin}), mapping reduces the mean key norm in every KV head (Figure~\ref{fig:key-norm}a).
With $B$'s queries fixed, attention to the requested code falls by nearly half (Figure~\ref{fig:key-norm}b).
For token $t$, layer $\ell$, and KV head $h$, we set the norm to $\rho_{t,\ell,h}$ while preserving direction via
\begin{equation}
 \widehat{k}_{t,\ell,h}
 = \rho_{t,\ell,h}\,\frac{\widetilde{k}_{t,\ell,h}}{\|\widetilde{k}_{t,\ell,h}\|_2},
 \qquad s<t\le L.
\label{eq:key-norm}
\end{equation}
For Qwen and Olmicro hybrids, we estimate each receiver head's mean native key norm on a subset of the validation data and use it as the default target.
Per-head recovery raises the transferred segment's share of total attention from 15.81\% to 22.32\%.

\subsection{Segment Correction in Full Attention}
\label{sec:segment-correction}

After per-head recovery, the requested code regains some attention but still receives about a quarter less than under native prefill (Figure~\ref{fig:key-norm}b).
Its share of attention within the transferred segment increases slightly (Figure~\ref{fig:key-norm}c).
We therefore adjust the mapped keys and values to help the receiver distinguish the requested record from similar ones.

\paragraph{Selecting segments.}
To identify segments likely to contain similar records, we use token repetition as a proxy.
For $d\geq512$, we use the token IDs in $Z^A_{s+1:L}$ to compute the probability that two distinct positions sampled uniformly from $u$ contain the same token.
We apply the correction when this probability is at least twice the median over 512-token windows from the validation data (Appendix~\ref{app:segment-correction}).
Otherwise, including for shorter segments, we keep the default key norms and mapped values.

\paragraph{Predicting key and value norms.}
At each position in a selected segment, we predict separate key and value norms for each receiver head from the corresponding source and mapped norms at that position.
The predicted key norm replaces the default $\rho_{t,\ell,h}$ in Equation~\ref{eq:key-norm}. We rescale the mapped value to its predicted norm as well.

\paragraph{Scaling keys within a segment.}
For each KV head, we then scale the keys about their mean over the transferred segment,
\begin{equation}
 k'_t=\bar{k}_u+g(\widehat{k}_t-\bar{k}_u),\quad
 \bar{k}_u=\frac{1}{d}\sum_{i=s+1}^{L}\widehat{k}_i .
\label{eq:segment-gain}
\end{equation}
For a fixed query, this multiplies logit differences within $u$ by $g\geq1$ while preserving the mean logit and ranking.
Scaling can sharpen an existing preference but cannot reverse an incorrect ranking.
Among all changes to the keys that scale within-segment logit differences by $g$ for every query, Equation~\ref{eq:segment-gain} minimizes the sum of squared changes (Appendix~\ref{app:segment-correction}).
We use a bounded gain that is largest, at fixed $L$, when local and transferred tokens are equally frequent. It equals one when $B$ has processed only its system prompt (Appendix~\ref{app:segment-correction}).

Predicting per-token norms increases the code's share of attention within the segment, and key scaling raises it further (Figure~\ref{fig:key-norm}c).
With both steps, the requested code receives about as much attention in the full context as under native prefill (Figure~\ref{fig:key-norm}b).

After appending the mapped keys and values, $B$ processes $q$ and generates its reply from the updated cache.

\subsection{Map Fitting and Self-Distillation}
\label{sec:cacheup-training}

For each transfer direction, we pair source features $z_i$ with native receiver vectors $y_i$ at matching positions in the same text.
For $N$ pairs, we fit each affine map by solving the ridge regression problem \citep{heo2026crossmodel}
\begin{equation}
 \min_{W,b}\ \sum_{i=1}^{N}\|Wz_i+b-y_i\|_2^2+\lambda\|W\|_F^2,
\label{eq:cacheup-ridge}
\end{equation}
where $\lambda$ is the effective penalty on the weights (Appendix~\ref{sec:app}).

For hybrid pairs, we solve for the maps in closed form on 4,000 training examples and select the Gated DeltaNet ridge penalties on 64 separate validation sequences.
We then refine only the full attention KV maps through self-distillation \citep{castin2026kvlingo} (Appendix~\ref{sec:training}).
On continuations generated by $B$, we minimize the sum of forward KL divergence and cross-entropy.
Both models and the recurrent maps remain frozen during self-distillation.
In the ablation without KV self-distillation, we keep the closed-form KV maps.
We fit the norm predictors separately for each set of KV maps.
For hybrid pairs, we use the first 16 validation sequences to fit these predictors and set the segment selection threshold (Appendix~\ref{app:segment-correction}).
\section{Experiments}
\label{sec:exps}
\subsection{Experimental Setup}
\label{sec:setup}

\begin{table*}[!t]
\centering
\small
\setlength{\tabcolsep}{1.6pt}
\renewcommand{\arraystretch}{1.23}
\begin{tabular*}{\linewidth}{@{\extracolsep{\fill}}llrrrrrrr@{}}
\toprule
\multirow{2}{*}[-2.6pt]{Model pair} &
  \multirow{2}{*}[-2.6pt]{Task group} &
  \multirow{2}{*}[-2.6pt]{\shortstack[r]{Incremental\\prefill}} &
  \multirow{2}{*}[-2.6pt]{\shortstack[r]{Direct state\\mapping}} &
  \multicolumn{2}{c}{KV-only transfer} &
  \multirow{2}{*}[-2.6pt]{HST} &
  \multirow{2}{*}[-2.6pt]{HST+} &
  \multirow{2}{*}[-2.6pt]{\textbf{CacheUp}} \\
\cmidrule(lr){5-6}
 & & & & Closed form & Trained & & & \\
\midrule
\multicolumn{9}{@{}l}{\textit{Qwen3.5 across sizes}} \\
\multirow{3}{*}{4B $\leftrightarrow$ 9B} & Single Handoff & 78.68 & 69.03 & 28.38 & 35.16 & 72.02 & 76.55 & \textbf{78.35} \\
 & Multi-Turn Interaction & 63.67 & 21.06 & 38.03 & 49.12 & 51.06 & 56.70 & \textbf{62.61} \\
 & Repeated Switches & 70.19 & 1.65 & 44.43 & 52.85 & 48.17 & 58.58 & \textbf{68.47} \\
\addlinespace[3pt]
\multirow{3}{*}{4B $\leftrightarrow$ 27B} & Single Handoff & 80.30 & 46.21 & 23.72 & 32.60 & 67.95 & 76.94 & \textbf{77.68} \\
 & Multi-Turn Interaction & 68.77 & 18.45 & 36.77 & 53.04 & 43.38 & 61.09 & \textbf{70.27} \\
 & Repeated Switches & 73.35 & 5.18 & 48.64 & 56.10 & 47.37 & 52.61 & \textbf{70.38} \\
\addlinespace[3pt]
\multirow{3}{*}{9B $\leftrightarrow$ 27B} & Single Handoff & 82.59 & 54.93 & 23.84 & 33.21 & 72.27 & 77.10 & \textbf{80.60} \\
 & Multi-Turn Interaction & 73.11 & 12.73 & 43.94 & 57.36 & 47.25 & 64.20 & \textbf{74.06} \\
 & Repeated Switches & 76.35 & 2.33 & 48.95 & 54.92 & 46.92 & 54.45 & \textbf{71.68} \\
\midrule
\multicolumn{9}{@{}l}{\textit{Olmicro base models}} \\
\multirow{3}{*}{1.4B $\leftrightarrow$ 2.7B} & Single Handoff & 53.52 & 9.14 & 9.19 & 11.10 & 12.91 & 19.58 & \textbf{27.10} \\
 & Multi-Turn Interaction & 54.01 & 39.11 & 47.37 & 46.73 & 38.12 & 36.83 & \textbf{48.02} \\
 & Repeated Switches & 70.97 & 5.76 & \textbf{51.19} & 50.57 & 21.35 & 21.76 & 50.05 \\
\bottomrule
\end{tabular*}
\caption{\textbf{Cache transfer across model sizes.}
We average scores over both starting orders. Bold marks the best transfer score per row.
Direct state mapping uses closed-form maps. HST, HST+, and CacheUp use trained maps.}
\label{tab:hybrid}
\end{table*}

\begingroup
\setlength{\parskip}{4pt plus 1pt}
\paragraph[Models and training data.]{Models and training data.}
Our main experiments cover all three pairings of the 4B, 9B, and 27B Qwen3.5 models, as well as the 1.4B and 2.7B Olmicro base models.
We also evaluate five attention-only pairs (Section~\ref{sec:attention-only}).
For each transfer direction, we fit one set of maps per method on the same 4,000 training examples and reuse the maps across tasks.
Each example consists of a prefix and a continuation generated by the receiver.
We draw the prefixes from FineWeb-Edu \citep{lozhkov2024fineweb}, OpenHermes~2.5 \citep{teknium2023openhermes}, \href{https://huggingface.co/datasets/nvidia/Nemotron-SFT-Instruction-Following-Chat-v2}{Nemotron SFT Chat v2}, and ShareGPT \citep{aeala2023sharegpt}.
For each receiver layer, CacheUp uses four source layers for full attention and one for Gated DeltaNet ($4+1$).
Unless otherwise stated, we use trained KV maps and closed-form recurrent input maps (Section~\ref{sec:cacheup-training}).

\begin{figure*}[!b]
  \centering
  \includegraphics[width=\textwidth,trim=0 11bp 0 6bp,clip]{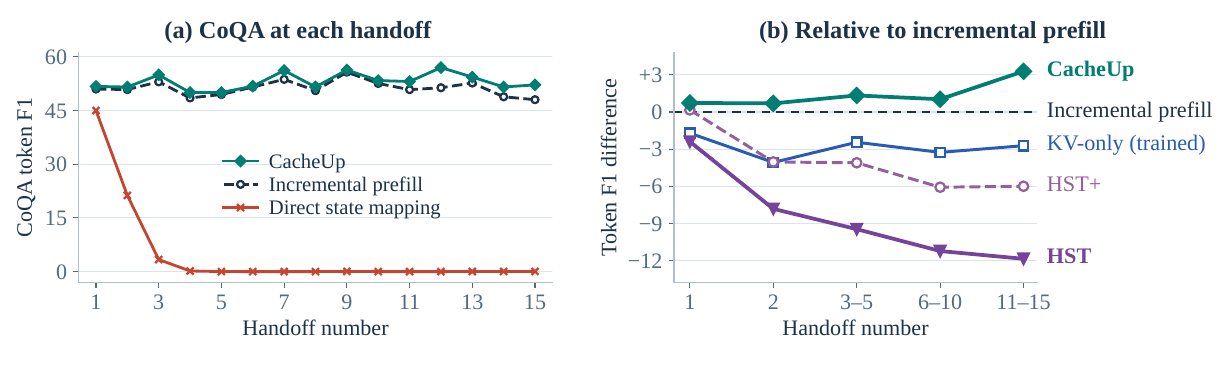}
  \caption{\textbf{Repeated switches on 16-turn CoQA.}
  (a) Token F1 after each handoff.
  (b) Token F1 minus incremental prefill F1, averaged over each handoff range.
  We average over both starting orders and all three Qwen3.5 pairs.}
  \label{fig:repeated-switches}
\end{figure*}

\paragraph{Benchmarks.}
By default, the models alternate turns.

\emph{Single Handoff} includes 100 RULER examples \citep{hsieh2024ruler} split evenly between 16K and 32K tokens.
LongBench-E \citep{bai2024longbench} contributes 200 few-shot and 100 document questions.
The first model reads the context or demonstrations and its partner answers the question.

\emph{Multi-Turn Interaction} tests how well a model resumes a task after its partner's turn. We use BFCL \citep{patil2025bfcl}, TextCraft \citep{prasad2024adapt}, five-turn CoQA \citep{reddy2019coqa}, and three-turn RecordLookup.
In RecordLookup, the models take turns reading name--code pairs. The final query asks for the code matching a given name.

\emph{Repeated Switches} tests whether the models maintain performance across successive handoffs. We use 16-turn CoQA, 12-turn RecordLookup, and LongMemEval \citep{wu2025longmemeval}.
The default schedule yields 10--18 handoffs per dialogue. We also evaluate these tasks on Qwen3.5 with a handoff every two turns.

\paragraph{Evaluation protocol.}
We average over both starting orders and weight benchmarks equally within each group.
For Single Handoff, we average RULER, the mean over two few-shot tasks, and the mean over five document tasks.
We weight groups and model pairs equally.
We score CoQA by token F1 and RecordLookup by exact match.
For Olmicro, we omit BFCL, TextCraft, and LongMemEval.
Appendix~\ref{sec:benchmarks} gives the evaluation details.

\paragraph{Baselines.}
We compare against incremental prefill under the same switching schedule.
\emph{KV-only transfer} appends the missing keys and values and leaves the receiver's recurrent state and convolution history unchanged.
We evaluate it before (\emph{Closed~form}) and after KV self-distillation (\emph{Trained}).
\emph{\mbox{Direct state mapping}} uses bilinear maps to combine states from multiple source heads.
\emph{HST}~\citep{cai2026beyond} learns an affine map for each group of heads.
Both methods replace the receiver's recurrent state and convolution history at each handoff.
\emph{HST+} keeps HST's recurrent and convolution maps and trains all KV map parameters with CacheUp's objective (Appendix~\ref{sec:training}).

\endgroup

\subsection{Task Performance}
\label{sec:hybrid-transfer}

\paragraph{Overall results.}
\emph{CacheUp} achieves the highest transfer score in all nine combinations of Qwen3.5 model pairs and task groups (Table~\ref{tab:hybrid}).
It trails incremental prefill by 1.44 points on average.
CacheUp comes within 1.65 points of incremental prefill on Single Handoff and exceeds it by 0.46 points on Multi-Turn Interaction.
On Repeated Switches, CacheUp leads HST+ by 14.97 points, \emph{KV-only (trained)} by 15.56, and HST by 22.69.

On Olmicro, \emph{CacheUp} leads the transfer methods in Table~\ref{tab:hybrid} on Single Handoff and Multi-Turn Interaction.

\paragraph{Stability across repeated switches.}
We use 16-turn CoQA to track performance across successive handoffs, as the models answer a question at every turn.
\emph{CacheUp}'s mean token F1 across the three Qwen3.5 pairs exceeds that of incremental prefill at all 15 handoffs (Figure~\ref{fig:repeated-switches}a).
With \emph{Direct state mapping}, token F1 falls to nearly zero by the fourth handoff on all three pairs.

CacheUp's lead over HST+ grows from 0.56 F1 points at the first handoff to 4.73 at the second, when the starting model first returns.
Over the final five handoffs, the lead averages 9.28 F1 points (Figure~\ref{fig:repeated-switches}b).

\begingroup
\setlength{\textfloatsep}{12pt plus 2pt minus 2pt}
\captionsetup[table]{skip=7pt}
\begin{table}[!t]
\centering
\small
\renewcommand{\arraystretch}{1.27}
\setlength{\tabcolsep}{6pt}
\begin{tabular*}{\linewidth}{@{\extracolsep{\fill}}lccc@{}}
\toprule
\multirow{2}{*}[-2.5pt]{Model pair} & \multirow{2}{*}[-2.5pt]{Incremental prefill} &
\multicolumn{2}{c@{}}{\textbf{CacheUp}} \\
\cmidrule(l{0.3em}){3-4}
 & & 1~turn & 2~turns \\
\midrule
4B $\leftrightarrow$ 9B & 70.19 & 68.47 & 67.30 \\
4B $\leftrightarrow$ 27B & 73.35 & 70.38 & 70.46 \\
9B $\leftrightarrow$ 27B & 76.35 & 71.68 & 71.09 \\
\midrule
Mean & 73.30 & 70.18 & 69.62 \\
\bottomrule
\end{tabular*}
\caption{\textbf{Switching every turn or every two turns on Qwen3.5.}
We average over both starting orders and the three \emph{Repeated Switches} tasks.
Prefill scores are for the one-turn schedule.}
\label{tab:two-turn-switches}
\end{table}
\FloatBarrier

\paragraph{Robustness to switching frequency.}
\label{sec:two-turn-switches}
When the returning model must catch up on two turns instead of one, CacheUp's average score changes by only 0.56 points with the same transfer maps (Table~\ref{tab:two-turn-switches}).
The difference remains below 1.2 points for every Qwen3.5 pair.

\subsection{Efficiency}
\label{sec:efficiency}

\begin{table*}[!b]
\centering
\small
\renewcommand{\arraystretch}{1.29}
\setlength{\tabcolsep}{4pt}
\begin{tabular*}{\linewidth}{@{\extracolsep{\fill}}lr*{3}{r}@{\hspace{1.6em}}*{3}{r}@{}}
\toprule
 & & \multicolumn{3}{c}{Smaller $\to$ larger} & \multicolumn{3}{c@{}}{Larger $\to$ smaller} \\
\cmidrule(lr){3-5}\cmidrule(l){6-8}
Model pair & $d$ & Prefill & CacheUp & Speedup & Prefill & CacheUp & Speedup \\
\midrule
\multirow{2}{*}{\shortstack[l]{Qwen3.5\\4B $\leftrightarrow$ 9B}} & 4,096 & 679.4 & 132.5 & 5.13$\times$ & 545.9 & 126.6 & 4.31$\times$ \\
 & 16,384 & 2327.4 & 307.6 & 7.57$\times$ & 1804.1 & 300.7 & 6.00$\times$ \\
\addlinespace[2pt]
\multirow{2}{*}{\shortstack[l]{Qwen3.5\\4B $\leftrightarrow$ 27B}} & 4,096 & 2043.6 & 275.3 & 7.42$\times$ & 546.8 & 131.1 & 4.17$\times$ \\
 & 16,384 & 7126.6 & 604.2 & 11.80$\times$ & 1812.6 & 332.7 & 5.45$\times$ \\
\addlinespace[2pt]
\multirow{2}{*}{\shortstack[l]{Qwen3.5\\9B $\leftrightarrow$ 27B}} & 4,096 & 2049.7 & 272.8 & 7.51$\times$ & 669.2 & 135.7 & 4.93$\times$ \\
 & 16,384 & 7133.4 & 605.1 & 11.79$\times$ & 2292.4 & 327.7 & 6.99$\times$ \\
\addlinespace[2pt]
\multirow{2}{*}{\shortstack[l]{Olmicro\\1.4B $\leftrightarrow$ 2.7B}} & 4,096 & 257.8 & 94.7 & 2.72$\times$ & 153.3 & 63.5 & 2.41$\times$ \\
 & 16,384 & 877.8 & 248.4 & 3.53$\times$ & 510.8 & 167.0 & 3.06$\times$ \\
\bottomrule
\end{tabular*}
\caption{\textbf{Time to first token (ms).}
The receiver lacks the last $d$ tokens of a 32,768-token history.
Speedup is relative to incremental prefill.}
\label{tab:efficiency}
\end{table*}

For each model pair in Table~\ref{tab:hybrid}, we test both handoff directions with the last 4K or 16K tokens missing from a 32K-token history.
The repeated text in each history triggers segment correction.
We measure TTFT from query arrival to the first output token, including cache transfer and query processing.
See Appendix~\ref{app:latency} for timing details.

Qwen3.5 uses Gated DeltaNet in three of every four layers, so incremental prefill already avoids quadratic attention in those layers.
Even so, CacheUp achieves a $5.13$--$11.80\times$ TTFT speedup over incremental prefill when a larger model takes over from a smaller one and a $4.17$--$6.99\times$ speedup in the reverse direction (Table~\ref{tab:efficiency}).
On Olmicro, the speedup ranges from $2.41\times$ to $3.53\times$.

{\clubpenalty=10000\widowpenalty=10000
Across all 16 settings in Table~\ref{tab:efficiency}, CacheUp spends less than 4.5\% of its TTFT predicting and restoring KV norms and scaling keys.\par}

\subsection{Generalization to Attention-Only Models}
\label{sec:attention-only}

We next examine whether CacheUp's approach to full attention generalizes to attention-only models.
We apply key norm recovery and segment correction (Sections~\ref{sec:key-norm-recovery} and~\ref{sec:segment-correction}) to trained KV maps across five Llama~3 and Qwen3 model pairs.
We compare with KV-Lingo \citep{castin2026kvlingo} and Cross-Model \citep{heo2026crossmodel}.
For Cross-Model, we translate only the missing segment at each switch.

\par\bigskip\noindent
\begin{minipage}{\linewidth}
\captionsetup{type=table,skip=7pt}
\centering
\small
\setlength{\tabcolsep}{1.2pt}
\renewcommand{\arraystretch}{1.28}
\begin{tabular*}{\linewidth}{@{\extracolsep{\fill}}lrrrr@{}}
\toprule
Model pair & \shortstack[r]{Incr.\\prefill} & \shortstack[r]{Cross-\\Model} & \shortstack[r]{KV-\\Lingo} & \textbf{CacheUp} \\
\midrule
Llama-3.2-3B $\leftrightarrow$ 3.1-8B & 53.54 & 40.60 & 45.23 & \textbf{48.24} \\
Qwen3-4B $\leftrightarrow$ 14B & 64.70 & 33.25 & 42.18 & \textbf{43.47} \\
Qwen3-8B $\leftrightarrow$ 14B & 68.50 & 37.27 & 48.37 & \textbf{50.99} \\
Qwen3-4B $\leftrightarrow$ 32B & 65.53 & 29.75 & 42.18 & \textbf{47.37} \\
Qwen3-8B $\leftrightarrow$ 32B & 68.58 & 34.26 & 48.17 & \textbf{52.85} \\
\midrule
Mean & 64.17 & 35.03 & 45.23 & \textbf{48.59} \\
\bottomrule
\end{tabular*}
\caption{\textbf{Results on attention-only model pairs.}
We average scores over both starting orders and weight the three task groups equally.
Bold marks the best transfer score per row.
Cross-Model uses closed-form maps. KV-Lingo and CacheUp use trained maps.}
\label{tab:attention-only}
\end{minipage}\par\bigskip

\emph{CacheUp} achieves the highest average transfer score on all five model pairs (Table~\ref{tab:attention-only}).
It outperforms KV-Lingo by 1.29--5.19 points, with an average gain of 3.36 points.
The largest gaps to incremental prefill occur on RULER and RecordLookup, where the models must retrieve specific information from long contexts (Table~\ref{tab:attention-datasets}).
See Appendix~\ref{app:attention-results} for per-dataset scores and ablations.

\endgroup

\begin{table*}[!t]
\centering
\begin{minipage}[t]{\columnwidth}
  \vspace{0pt}%
\centering
\footnotesize
\setlength{\tabcolsep}{2pt}
\renewcommand{\arraystretch}{1.12}
\begin{tabular*}{\linewidth}{@{\extracolsep{\fill}}lrrr@{}}
\toprule
 & Single & Multi-Turn & Repeated \\
Setting & Handoff & Interaction & Switches \\
\midrule
Incremental prefill & 80.52 & 68.52 & 73.30 \\
\midrule
\textbf{CacheUp} & 78.88 & 68.98 & 70.18 \\
\quad w/o KV self-distillation & 70.04 & 66.34 & 60.57 \\
\quad w/o segment correction & 77.88 & 67.78 & 62.15 \\
\midrule
\multicolumn{4}{@{}l}{\textit{Gated DeltaNet layers}} \\
Overwrite state & 76.94 & 19.98 & 2.87 \\
Add state update & 76.84 & 54.13 & 44.19 \\
\midrule
\multicolumn{4}{@{}l}{\textit{Full attention layers}} \\
w/o key norm recovery & 76.39 & 53.35 & 52.06 \\
\bottomrule
\end{tabular*}
\caption{\textbf{Ablations on Qwen3.5.}
Scores average both starting orders and the three cross-size pairs.
The last three rows use \emph{w/o segment correction} as their reference and share its trained KV maps.}
\label{tab:ablation}
\end{minipage}\hfill%
\begin{minipage}[t]{\columnwidth}
  \vspace{0pt}%
  \captionsetup{type=figure}
\centering
  \includegraphics[width=\columnwidth]{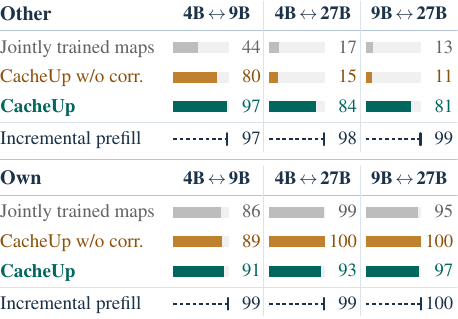}
  \caption[12-turn RecordLookup on Qwen3.5.]{\textbf{12-turn RecordLookup on Qwen3.5.}
  Exact match (\%) on records the partner (\emph{Other}) or receiver (\emph{Own}) read first.
  For \emph{Jointly trained maps}, we update KV and recurrent input maps via self-distillation and omit key norm recovery and segment correction.}
  \label{fig:record-origin}
\end{minipage}
\end{table*}

\FloatBarrier
\subsection{Ablation Study}
\label{sec:ablation}

\paragraph{Recurrent state update.}
CacheUp's recurrent update outperforms both alternatives across all three task groups, with the largest gains on Repeated Switches (Table~\ref{tab:ablation}).
While \emph{Overwrite state} replaces the receiver's recurrent state, \emph{Add state update} retains the contribution of its prior state in Equation~\ref{eq:segment-transition}.
The latter trails by 0.10 points on Single Handoff but leads by 41.32 points on Repeated Switches.
\emph{Add state update} translates the update accumulated by the source model over the missing segment, whereas CacheUp translates the token-level inputs and applies the receiver's own recurrence.
With segment correction disabled, using the receiver's recurrence raises the Repeated Switches score from 44.19 to 62.15.

{\widowpenalty=10000
\paragraph{Key norm recovery.}
Per-head key norm recovery improves performance across all three task groups, with the largest gain on Multi-Turn Interaction, from 53.35 to 67.78 (Table~\ref{tab:ablation}).\par}

\paragraph{Segment correction.}
Segment correction improves the average score on Repeated Switches by 8.02 points (Table~\ref{tab:ablation}), driven by a 24.7 percentage point gain in exact match on 12-turn RecordLookup.
Exact match rises from 35.3\% to 87.3\% on the partner's records and falls from 96.3\% to 93.7\% on the receiver's own records (Figure~\ref{fig:record-origin}).
With trained KV maps, combining norm prediction and key scaling outperforms either component alone (Appendix~\ref{app:components}).
\FloatBarrier
\section{Conclusion}
\label{sec:con}

CacheUp lets a hybrid language model resume a dialogue without a full forward pass over the turns it missed.
In Gated DeltaNet layers, the returning model advances its retained state by applying its own recurrence to translated inputs from its partner.
In full attention layers, CacheUp restores key norms to calibrate attention across retained and transferred tokens.
Across three Qwen3.5 model pairs, CacheUp outperforms all cache transfer baselines in each of the three task groups.
It trails incremental prefill by only 1.44 points on average while achieving a $4.17$--$11.80\times$ speedup in time to first token.
We find that recurrent update strategies with similar performance on single-handoff tasks can differ sharply when models switch repeatedly.

\flushcolsend

\clearpage
\appendix

\section{Model Pairs and Map Fitting}
\label{sec:app}

\paragraph{Hybrid models.}
We test all three pairings of the 4B, 9B, and 27B versions of Qwen3.5 \citep{qwen2026qwen35}.
We also pair the 1.4B and 2.7B Olmicro base models \citep{samaga2026olmicro}.
Table~\ref{tab:hybrid-architectures} lists the layer counts and the number of value heads in each Gated DeltaNet (GDN) layer.

\begin{table}[!ht]
\centering
\footnotesize
\setlength{\tabcolsep}{1.5pt}
\renewcommand{\arraystretch}{1.10}
\begin{tabular*}{\linewidth}{@{\extracolsep{\fill}}lrrrr@{}}
\toprule
\multirow{2}{*}{Model} & \multicolumn{3}{c}{Layers} &
  \multirow{2}{*}{\shortstack[r]{Value heads\\per GDN layer}} \\
\cmidrule(lr){2-4}
 & Total & Full attn. & GDN & \\
\midrule
Qwen3.5-4B  & 32 & 8  & 24 & 32 \\
Qwen3.5-9B  & 32 & 8  & 24 & 32 \\
Qwen3.5-27B & 64 & 16 & 48 & 48 \\
\addlinespace[2pt]
Olmicro-1.4B & 20 & 4 & 16 & 16 \\
Olmicro-2.7B & 30 & 6 & 24 & 16 \\
\bottomrule
\end{tabular*}
\caption{\textbf{Hybrid model architectures.}
Each GDN layer maintains one recurrent state matrix per value head.}
\label{tab:hybrid-architectures}
\end{table}

\paragraph{Attention-only models.}
We pair Qwen3-4B and Qwen3-8B (36 layers each) with both Qwen3-14B (40 layers) and Qwen3-32B (64 layers) \citep{qwen2025qwen3}.
We also pair Llama-3.2-3B-Instruct (28 layers) with Llama-3.1-8B-Instruct (32 layers) \citep{meta2024llama}.
For both hybrid and attention-only models, we disable thinking where supported.

\paragraph{Source layer selection.}
For CacheUp on hybrid models, we select 64 evenly spaced sequences from the 4,000 calibration sequences.
From each, we sample up to 32 evenly spaced positions within the first 1,024 tokens.
For each receiver layer, we rank source layers of the same type by mean regression $R^2$. We select the four highest-ranked layers for full attention and the highest-ranked layer for Gated DeltaNet ($4+1$).
We average $R^2$ over keys and values for full attention and over the four input branches for Gated DeltaNet.

\paragraph{Fitting the maps.}
Each of the four datasets in Section~\ref{sec:setup} contributes 1,000 training prefixes.
We fit the maps on all 4,000 sequences using every fourth token.
Both models process each prefix and the receiver's continuation to produce paired activations.
For each full attention layer in $B$, we concatenate keys and values separately across four full attention layers in $A$.
Each map predicts all receiver heads jointly.
For models with rotary position embeddings, we undo $A$'s key rotation before mapping and apply $B$'s rotation afterward.
We report ridge penalties as $\lambda/N$, using the notation of Equation~\ref{eq:cacheup-ridge}.
For full attention, we use $0.01$.
For Gated DeltaNet, we standardize each source feature before fitting and test five penalties from $10^{-6}$ to $10^{-2}$ in powers of ten.
For each layer and branch, we select the penalty with the lowest mean squared error on a separate set of 64 validation sequences.

\paragraph{Convolution history.}
A causal convolution of width $w$ uses the current input and the preceding $w-1$ inputs.
The Gated DeltaNet implementation stores $w$ positions in its convolution buffer.
To refresh the query channels, we translate the last $\min(d,w)$ query projections of $u$ and retain the most recent $w-d$ buffered inputs when $d<w$.

\section{Training and Baseline Details}
\label{sec:training}

\paragraph{KV-only transfer and Direct state mapping.}
Both baselines start from the closed-form KV maps in Appendix~\ref{sec:app} without key norm recovery or segment correction.
For \emph{KV-only (trained)}, the receiver starts each training continuation with the recurrent state and convolution history it computed on the prefix.
At each handoff, \emph{KV-only transfer} leaves both unchanged.
For \emph{Direct state mapping}, we select four source heads for each receiver head and sum their bilinear transformations.
We fit the left and right factors of each transformation by alternating ridge regression and map the convolution history separately.

\paragraph{Hybrid State Transfer.}
We adapt HST \citep{cai2026beyond} to repeated handoffs by appending only the missing KV pairs and replacing the recurrent matrices and convolution histories at each switch.
For each receiver layer, we select four source recurrent layers by the mean $R^2$ across head groups.
Within each group, an affine map combines the source value heads at the same matrix coordinate, sharing weights across coordinates.
We fit the convolution map from the highest-ranked source layer and freeze it.

\paragraph{Training HST and HST+.}
We use the same natural-text continuations as for CacheUp. The original HST training data also include math solutions and multiple-choice questions.
Starting from the closed-form maps, we first update the recurrent maps using the sum of forward KL divergence and relative squared error on the recurrent matrices.
For 4B~$\to$~27B, we then learn a state-conditioned correction from the row and column means of the mapped matrices \citep[Eq.~5]{cai2026beyond}.
These stages use up to the first 32 tokens of each continuation.

In the final stage, we freeze the recurrent and convolution maps and initialize both variants with the same closed-form KV maps.
\emph{HST} learns rank-4 updates to the KV mapping weights by minimizing forward KL divergence on up to the first 32 tokens of each continuation \citep[Sections~4.3--4.4]{cai2026beyond}.
\emph{HST+} updates all KV mapping weights and biases over the full continuation using CacheUp's training objective (Equation~\ref{eq:training-loss}).

\paragraph{Ablation variants.}
Both Gated DeltaNet ablations keep per-head key norm recovery in full attention layers.
\emph{Overwrite state} uses the recurrent map from \emph{Direct state mapping} in Table~\ref{tab:hybrid}.
\emph{Add state update} follows Equation~\ref{eq:segment-transition} and sets $\widehat H_L=H_s\widehat\Phi_u+\widehat U_u$.
The first term runs Equation~\ref{eq:gated-delta-setting} from $H_s$ with translated keys and gates and zero values.
The second term translates the source state accumulated over $u$ from zero.

\paragraph{Training on hybrid models.}
Both models stay frozen during training.
Let $y_{1:n}$ be the receiver's own generated continuation, capped at 8,192 tokens.
Let $p_i$ and $\widehat p_i$ be the receiver's next-token distributions under its native and translated caches, given the same teacher-forced history $y_{<i}$.
For CacheUp, \emph{KV-only (trained)}, and HST+, we average the sum of forward KL divergence and cross-entropy over the response tokens,
\begin{equation}
 \mathcal L=\frac{1}{n}\sum_{i=1}^{n}\Bigl[\mathrm{KL}\bigl(p_i\,\|\,\widehat p_i\bigr)-\log\widehat p_i(y_i)\Bigr].
\label{eq:training-loss}
\end{equation}
We average $\mathcal L$ over examples and update all weights and biases of the full attention KV maps.
CacheUp keeps its Gated DeltaNet input maps and per-head target key norms fixed.
The mapping files total 14.29\,GiB across the eight directions in Table~\ref{tab:hybrid}.

\paragraph{Optimization.}
Each training stage takes 250 steps with a batch size of 16, making one pass over the 4,000 calibration sequences.
HST and HST+ each use two stages per direction, plus a third for 4B~$\to$~27B.
CacheUp and \emph{KV-only (trained)} each use one stage.
All hybrid runs use AdamW \citep{loshchilov2019adamw} with no weight decay, gradient norm clipping at 1, and seed 42.
The learning rate warms up for 7 steps and then follows cosine decay.
For hybrid models, the default peak learning rate is $5\times10^{-5}$.

\paragraph{Attention-only pairs.}
In Table~\ref{tab:attention-only}, our implementation of KV-Lingo adds the cross-entropy term in Equation~\ref{eq:training-loss} to the original KL objective and uses a peak learning rate of $10^{-4}$.
We use the same loss for our trained Qwen3 maps.
We train each Llama~3 layer's maps independently on up to the first 512 tokens of each continuation.
We minimize the KL divergence between attention distributions and the relative mean squared error of attention outputs computed with the receiver's native attention weights.
On segments that the correction does not select, both Qwen3 variants and our closed-form Llama~3 maps scale each translated key relative to the source key norms at that position.
Our trained Llama~3 maps use fixed per-head mean key norms.
On selected segments, \emph{CacheUp} applies segment correction (Section~\ref{sec:segment-correction}) to the closed-form and trained maps, as described in Appendix~\ref{app:segment-correction}.
With segment correction disabled (\emph{w/o corr.}), we use the default target for every segment.

\section{Evaluation Benchmarks}
\label{sec:benchmarks}

\paragraph{Sample sizes.}
In Tables~\ref{tab:hybrid} and~\ref{tab:attention-only}, we evaluate 1,100 examples per model pair (800 for Olmicro), each in both starting orders.
Single Handoff, Multi-Turn Interaction, and Repeated Switches contribute 400, 400, and 300 examples, respectively (400, 200, and 200 for Olmicro).
Each benchmark except the LongBench-E few-shot subset contributes 100 examples. We count each version of CoQA and RecordLookup separately.

\paragraph{Decoding.}
We reset the sampling seed to 42 for each example and use top-$k$ sampling with $k=20$.
For Qwen3, we use temperature 0.6 and top-$p$ sampling with $p=0.95$.
For Llama~3 and the hybrid models, we use temperature 0.7 and $p=0.8$.
Olmicro samples only on RULER and LongBench-E and decodes greedily on CoQA and RecordLookup.
For Qwen3.5, we apply a presence penalty of 1.5 to tokens already generated in the current response.

\subsection{RecordLookup}
\label{sec:record-origin}

Each batch of name--code pairs receives the fixed reply “Records saved.”
The model generates only the final answer.
After trimming whitespace, we require an exact match to the requested eight-digit code.

In Figure~\ref{fig:record-origin}, \emph{Other} denotes records first read by the partner model and \emph{Own} denotes records first read by the answering model.

The three-turn version uses two batches totaling 4K or 16K tokens, with 1K tokens in the second batch.
The 12-turn version divides the available space in an 8K or 16K context evenly among 11 batches.
Under the default schedule, we query 25 records of each origin per version and length and evaluate both starting orders.
We reuse the same 100 dialogues for the other 12-turn schedules.
Switching every two turns gives five handoffs.
In each starting order, 45 queries concern records first read by the answering model and 55 concern its partner's records.

We place a distractor in another batch.
Its code shares the last six digits of the target code.
In the 12-turn version, the two records have consecutive identifiers and appear in adjacent turns.

\subsection{Interactive Tasks and CoQA}

\paragraph{BFCL.}
We use the multi-turn base split of BFCL v4.
The models switch between user turns, so the tool calls within a turn stay with one model.
We check the resulting environment state and tool outputs against the reference.

\paragraph{TextCraft.}
The models switch between actions as they work toward a shared crafting goal.
Each model receives the environment's response to its partner's action.
We use the environment reward to score task completion.

\paragraph{CoQA.}
All models receive the story.
We use the first five or 16 questions and keep the generated answers in the dialogue history.
We average token F1 from turn~2 onward under all schedules.
When models switch every two turns, seven of the 15 scored answers immediately follow a handoff.

\subsection{Single Handoff}

For RULER and LongBench-E, the first model reads the context and gives a fixed acknowledgment.
Its partner receives the question after one handoff.

\paragraph{RULER.}
We sample 50 examples at each length (16K and 32K).
Single-key and multi-key retrieval contribute nine examples each per length.
Multi-value retrieval, multi-query retrieval, variable tracking, and question answering contribute eight each.
We score the fraction of reference strings found in the response, ignoring case.
For question answering, any matching reference suffices.

\paragraph{LongBench-E.}
The first model reads demonstrations for 200 few-shot questions and documents for the remaining 100.
We use 100 few-shot questions from TriviaQA \citep{joshi2017triviaqa} and 100 from TREC \citep{li2002trec}.
The document tasks include 20 questions each from Qasper \citep{dasigi2021qasper}, HotpotQA \citep{yang2018hotpotqa}, and 2WikiMultihopQA \citep{ho2020twowiki}.
MultiFieldQA-en and PassageRetrieval-en \citep{bai2024longbench} contribute 20 questions each.
We weight tasks equally within each subset.

\subsection{LongMemEval}
We replay 10--18 exchanges from the recorded sessions, assigning replies to the two models according to the switching schedule.
On the final turn, we provide the current date and ask a question about the history.
The questions cover reasoning across sessions, knowledge updates, and temporal reasoning.
Qwen3-32B compares the answer with the reference and accepts equivalent wording.

\raggedbottom
\section{Segment Correction}
\label{app:segment-correction}

For each transfer direction between hybrid models, we use the first 16 of the receiver's 64 held-out sequences (Appendix~\ref{sec:app}).
Each sequence consists of a FineWeb-Edu prefix and the receiver's continuation.
For attention-only pairs, we use up to the first 1,024 tokens of each of 16 FineWeb-Edu prefixes.

\paragraph{Selecting segments.}
For segments of length $d\geq512$, let $n_i$ count occurrences of token ID $i$ in $u$.
From these counts, we compute the probability that two distinct positions sampled uniformly from $u$ contain the same token, $\sum_i n_i(n_i-1)/[d(d-1)]$.
For hybrid models, we compute this probability on the first 512 tokens of each of the 16 held-out sequences and set the threshold to twice the median (approximately 2.28\% for Qwen and 1.79\% for Olmicro).
The attention-only Qwen3 and Llama~3 pairs reuse the Qwen threshold.
We use 512 tokens as both the window for estimating the threshold and the minimum segment length. This restriction excludes short segments, for which a small number of repeated tokens can dominate the estimate. The window length and the factor of two are heuristic choices.

\paragraph{Predicting norms.}
We use up to the first 1,024 tokens of each of these sequences to fit separate ridge regressions for keys and values in each receiver layer and KV head.
Each predictor uses the corresponding norms of all heads in the four selected source layers and the norm of the translated vector before rescaling, all at the same position.
We standardize the features, use a penalty of 0.01 with mean squared error, and clip predictions to the head's observed range of native norms.

\paragraph{Choosing the gain.}
After transferring $u$, $B$'s cache covers $L$ dialogue tokens. Of these, $a=n_s^B$ were processed locally and $b=L-n_s^B$ arrived through transfer, including the $d$ tokens in $u$.
In Equation~\ref{eq:segment-gain}, we set
\[
 g=1+\frac{0.115\,x}{2048+x},\qquad x=\frac{4ab}{a+b}.
\]
Since $x=L-(a-b)^2/L$, the gain is largest at $a=b$ for a fixed history length and equals one when $a=0$.
The two constants control the strength and saturation of this heuristic. The increase $g-1$ is bounded above by $0.115$ and reaches half that bound at $x=2048$.

\paragraph{Why center the keys?}
To scale every pairwise logit difference within $u$ by $g$ for every query, the keys must satisfy $k'_i-k'_j=g(\widehat{k}_i-\widehat{k}_j)$ for all $i,j$ in $u$.
Thus $k'_i=g\widehat{k}_i+c$ for a common vector $c$.
The sum of squared changes is $\sum_{i=s+1}^{L}\|(g-1)\widehat{k}_i+c\|_2^2$.
Differentiating this strictly convex quadratic with respect to $c$ gives the unique minimizer $c=(1-g)\bar{k}_u$, yielding Equation~\ref{eq:segment-gain}.

For a fixed query, let $z_i$ denote the logits in $u$ and $\bar z$ their mean.
Scaling the keys gives logits $\bar z+g(z_i-\bar z)$.
If the logits are nonconstant, the sum $\sum_{i=s+1}^{L}\exp(\bar z+g(z_i-\bar z))$ is strictly convex in $g$ and has zero derivative at $g=0$.
It therefore increases for $g>0$.
With at least one unmasked token outside $u$ and all outside logits fixed, increasing $g$ above one raises the total attention to $u$.

\paragraph{Results beyond repeated switches.}
Across the three Qwen3.5 pairs, segment correction raises the mean RULER score from 91.83 to 93.45 with trained KV maps.
RULER has a single handoff, so $g=1$ and the gain comes from norm prediction alone.

\subsection{Components of the Correction}
\label{app:components}

We vary norm prediction and key scaling independently while keeping the trained KV maps fixed (Table~\ref{tab:components}).
All 11 handoffs in each 12-turn RecordLookup dialogue meet the criteria for segment correction.
With norm prediction alone, we predict key and value norms and set $g=1$ in Equation~\ref{eq:segment-gain}.
With key scaling alone, we keep default per-head key norm recovery, leave mapped values unchanged, and scale keys about their segment mean by $g$.

Key scaling alone improves exact match by 15.17 percentage points, compared with 9.00 points for norm prediction alone.
Adding norm prediction to key scaling raises exact match from 81.00\% to 90.50\%.

\begin{table}[!htb]
\centering
\small
\setlength{\tabcolsep}{3pt}
\renewcommand{\arraystretch}{1.10}
\begin{tabular*}{\linewidth}{@{\extracolsep{\fill}}ccr@{}}
\toprule
Predict norms & Scale keys & Exact match (\%) \\
\midrule
No & No & 65.83 \\
Yes & No & 74.83 \\
No & Yes & 81.00 \\
Yes & Yes & 90.50 \\
\bottomrule
\end{tabular*}
\caption{\textbf{Segment correction on 12-turn RecordLookup.}
We evaluate 100 dialogues with trained KV maps across three Qwen3.5 pairs and both starting orders, for 600 queries in total.}
\label{tab:components}
\end{table}

\FloatBarrier
\section{Handoff Latency}
\label{app:latency}

\subsection{Timing protocol}

Each 32,768-token history consists of a 32-token system prompt followed by repeated English text.
The source processes the entire history before the 32-token query arrives.

We run one model on each of two 80\,GB A100 GPUs in BF16 with a batch size of one.
We use the same histories and queries for both methods and report the median of ten runs after three warm-up runs.
Timing includes copying the retained cache and ends when the first output token reaches the CPU.
For CacheUp, it also includes segment selection, inter-GPU transfer, cache updates, and query processing.
We prepare CUDA graphs for both methods before timing.

\subsection{GPU time by operation}
\label{app:efficiency-components}

For each of the 16 settings in Table~\ref{tab:efficiency}, we use CUDA events to time each operation during three separate handoffs.
We sum the times for each operation within a handoff and take the median across handoffs.
Operations on different streams can overlap.

For key norm recovery and segment correction, we time two steps on the receiver.
The first predicts and restores per-token key and value norms. The second scales keys about their segment mean.
Only end-to-end TTFT includes the time to select segments.

\raggedend
\onecolumn

We divide the sum of the two median GPU times by CacheUp's median TTFT (Table~\ref{tab:efficiency-ratios}).
This ratio ranges from 2.08\% to 4.49\% on Qwen3.5 and from 2.63\% to 4.44\% on Olmicro.

\begin{table}[!ht]
\centering
\small
\setlength{\tabcolsep}{4pt}
\renewcommand{\arraystretch}{1.15}
\begin{tabular*}{\linewidth}{@{\extracolsep{\fill}}lrrrr@{}}
\toprule
 & \multicolumn{2}{c}{$d=4{,}096$} & \multicolumn{2}{c@{}}{$d=16{,}384$} \\
\cmidrule(lr){2-3}\cmidrule(l){4-5}
Direction & Recurrence & Norms + scaling & Recurrence & Norms + scaling \\
\midrule
\multicolumn{5}{@{}l}{\textbf{Qwen3.5}} \\
4B $\to$ 9B & 12.77 & 2.59 & 21.37 & 4.18 \\
9B $\to$ 4B & 12.71 & 2.64 & 21.51 & 4.26 \\
4B $\to$ 27B & 9.11 & 2.08 & 16.63 & 3.48 \\
27B $\to$ 4B & 8.25 & 2.95 & 13.32 & 4.49 \\
9B $\to$ 27B & 9.21 & 2.09 & 16.65 & 3.44 \\
27B $\to$ 9B & 7.90 & 2.83 & 12.66 & 4.47 \\
\addlinespace[3pt]
\multicolumn{5}{@{}l}{\textbf{Olmicro}} \\
1.4B $\to$ 2.7B & 15.59 & 2.63 & 23.57 & 3.65 \\
2.7B $\to$ 1.4B & 15.33 & 3.13 & 23.48 & 4.44 \\
\bottomrule
\end{tabular*}
\caption{\textbf{GPU time as a percentage of CacheUp's TTFT in Table~\ref{tab:efficiency}.}
Recurrence covers the Gated DeltaNet state update, including key normalization.
The second column for each length combines KV norm prediction and recovery with key scaling in full attention layers.}
\label{tab:efficiency-ratios}
\end{table}

\section{Results by Hybrid Model Pair}
\label{app:hybrid-results}

\subsection{Comparisons with and without gradient updates}

\paragraph{Bilinear state correction (Bilinear).}
Following \citet{kvedaras2026hybrid}, we fit a separate bilinear map for each head's final recurrent state and an affine map for the convolution history.
We translate keys before normalization and apply the receiver's native key normalization.
The trained version updates the KV maps, bilinear factors and convolution maps using forward KL divergence.
On 4B~$\leftrightarrow$~9B, the only compatible Qwen3.5 pair, CacheUp outperforms \emph{Bilinear} across all three task groups both before and after training.

\paragraph{LatentPort.}
We reproduce LatentPort in both directions between Qwen3.5-4B and 9B (Tables~\ref{tab:hybrid-closed} and~\ref{tab:hybrid-trained}).
We use the correction hyperparameters reported by \citet[Appendix~C]{villani2026latentport}.

\par\medskip\noindent\begin{minipage}{\linewidth}
\captionsetup{type=table,skip=6pt}
\centering
\footnotesize
\setlength{\tabcolsep}{1.5pt}
\begin{tabular*}{\linewidth}{@{\extracolsep{\fill}}llrrrrrrr@{}}
\toprule
Model pair & Task group & \shortstack[r]{Incremental\\prefill} & \shortstack[r]{KV-only\\transfer} & \shortstack[r]{Direct state\\mapping} & Bilinear & LatentPort & HST & \textbf{CacheUp} \\
\midrule
\multirow{3}{*}{4B $\leftrightarrow$ 9B} & Single Handoff & 78.68 & 28.38 & 69.03 & 74.27 & 52.19 & 69.76 & \textbf{75.99} \\
 & Multi-Turn Interaction & 63.67 & 38.03 & 21.06 & 57.10 & 32.84 & 48.70 & \textbf{62.10} \\
 & Repeated Switches & 70.19 & 44.43 & 1.65 & 58.28 & 31.64 & 44.24 & \textbf{68.49} \\
\addlinespace[3pt]
\multirow{3}{*}{4B $\leftrightarrow$ 27B} & Single Handoff & 80.30 & 23.72 & 46.21 & N/A & N/A & 42.79 & \textbf{64.34} \\
 & Multi-Turn Interaction & 68.77 & 36.77 & 18.45 & N/A & N/A & 36.71 & \textbf{66.19} \\
 & Repeated Switches & 73.35 & 48.64 & 5.18 & N/A & N/A & 46.67 & \textbf{54.91} \\
\addlinespace[3pt]
\multirow{3}{*}{9B $\leftrightarrow$ 27B} & Single Handoff & 82.59 & 23.84 & 54.93 & N/A & N/A & 54.63 & \textbf{69.79} \\
 & Multi-Turn Interaction & 73.11 & 43.94 & 12.73 & N/A & N/A & 40.32 & \textbf{70.72} \\
 & Repeated Switches & 76.35 & 48.95 & 2.33 & N/A & N/A & 44.92 & \textbf{58.30} \\
\midrule
\multirow{3}{*}{1.4B $\leftrightarrow$ 2.7B} & Single Handoff & 53.52 & 9.19 & 9.14 & 12.87 & N/A & 7.65 & \textbf{14.47} \\
 & Multi-Turn Interaction & 54.01 & 47.37 & 39.11 & 42.76 & N/A & 40.49 & \textbf{55.75} \\
 & Repeated Switches & 70.97 & 51.19 & 5.76 & 21.35 & N/A & 15.70 & \textbf{54.35} \\
\bottomrule
\end{tabular*}
\caption{\textbf{Hybrid models without gradient updates.}
All methods use their initial maps. HST and HST+ share the same initialization. Bold marks the highest transfer score in each row.
Bilinear requires matching head counts and state dimensions. LatentPort requires matching layer and head layouts. N/A marks incompatible pairs.}
\label{tab:hybrid-closed}
\end{minipage}\par

\par\medskip\noindent\begin{minipage}{\linewidth}
\captionsetup{type=table,skip=6pt}
\centering
\footnotesize
\setlength{\tabcolsep}{1.5pt}
\begin{tabular*}{\linewidth}{@{\extracolsep{\fill}}llrrrrrrr@{}}
\toprule
Model pair & Task group & \shortstack[r]{Incremental\\prefill} & \shortstack[r]{KV-only\\transfer} & Bilinear & LatentPort & HST & HST+ & \textbf{CacheUp} \\
\midrule
\multirow{3}{*}{4B $\leftrightarrow$ 9B} & Single Handoff & 78.68 & 35.16 & 76.52 & 59.72 & 72.02 & 76.55 & \textbf{78.35} \\
 & Multi-Turn Interaction & 63.67 & 49.12 & 57.20 & 42.13 & 51.06 & 56.70 & \textbf{62.61} \\
 & Repeated Switches & 70.19 & 52.85 & 65.45 & 29.77 & 48.17 & 58.58 & \textbf{68.47} \\
\addlinespace[3pt]
\multirow{3}{*}{4B $\leftrightarrow$ 27B} & Single Handoff & 80.30 & 32.60 & N/A & N/A & 67.95 & 76.94 & \textbf{77.68} \\
 & Multi-Turn Interaction & 68.77 & 53.04 & N/A & N/A & 43.38 & 61.09 & \textbf{70.27} \\
 & Repeated Switches & 73.35 & 56.10 & N/A & N/A & 47.37 & 52.61 & \textbf{70.38} \\
\addlinespace[3pt]
\multirow{3}{*}{9B $\leftrightarrow$ 27B} & Single Handoff & 82.59 & 33.21 & N/A & N/A & 72.27 & 77.10 & \textbf{80.60} \\
 & Multi-Turn Interaction & 73.11 & 57.36 & N/A & N/A & 47.25 & 64.20 & \textbf{74.06} \\
 & Repeated Switches & 76.35 & 54.92 & N/A & N/A & 46.92 & 54.45 & \textbf{71.68} \\
\midrule
\multirow{3}{*}{1.4B $\leftrightarrow$ 2.7B} & Single Handoff & 53.52 & 11.10 & 22.49 & N/A & 12.91 & 19.58 & \textbf{27.10} \\
 & Multi-Turn Interaction & 54.01 & 46.73 & 44.97 & N/A & 38.12 & 36.83 & \textbf{48.02} \\
 & Repeated Switches & 70.97 & \textbf{50.57} & 25.89 & N/A & 21.35 & 21.76 & 50.05 \\
\bottomrule
\end{tabular*}
\caption{\textbf{Hybrid models with gradient updates.}
HST and HST+ differ only in how we train the KV maps (Appendix~\ref{sec:training}).
Each direction uses its own fitted maps. Bold marks the highest transfer score shown in each row. N/A follows Table~\ref{tab:hybrid-closed}.}
\label{tab:hybrid-trained}
\end{minipage}\par

\subsection{Single handoff with LatentPort}
{\small LatentPort's \href{https://huggingface.co/latentport/LPBridge-Qwen3.5-4b-Qwen3.5-9b}{publicly released weights} allow a direct comparison with our reproduction on 400 questions (Table~\ref{tab:latentport-single}).\par}

\par\medskip\noindent\begin{minipage}{\linewidth}
\captionsetup{type=table,skip=6pt}
\centering
\small
\setlength{\tabcolsep}{5pt}
\renewcommand{\arraystretch}{1.15}
\begin{tabular*}{\linewidth}{@{\extracolsep{\fill}}lrr@{}}
\toprule
Benchmark & Released checkpoint & Our reproduction \\
\midrule
RULER & 70.10 & 67.25 \\
LongBench-E few-shot & 72.93 & 73.08 \\
LongBench-E documents & 61.24 & 61.81 \\
\midrule
Mean & 68.09 & 67.38 \\
\bottomrule
\end{tabular*}
\caption{\textbf{LatentPort on a single handoff from Qwen3.5-4B to 9B.}
The mean gives equal weight to RULER and the two LongBench-E subsets.}
\label{tab:latentport-single}
\end{minipage}\par

\section{Results by Attention-Only Model Pair}
\label{app:attention-results}

For the five pairs in Table~\ref{tab:attention-only}, Table~\ref{tab:attention-all} compares closed-form CacheUp with Cross-Model and trained CacheUp with KV-Lingo.

\par\medskip\noindent\begin{minipage}{\linewidth}
\captionsetup{type=table,skip=6pt}
\centering
\small
\setlength{\tabcolsep}{2.5pt}
\renewcommand{\arraystretch}{1.20}
\begin{tabular*}{\linewidth}{@{\extracolsep{\fill}}llrrrrr@{}}
\toprule
 & & & \multicolumn{2}{c}{Without gradient updates} & \multicolumn{2}{c@{}}{With gradient updates} \\
\cmidrule(lr){4-5}\cmidrule(l){6-7}
Model pair & Task group & \shortstack[r]{Incremental\\prefill} & Cross-Model & CacheUp & KV-Lingo & CacheUp \\
\midrule
\multirow{3}{*}{Llama-3.2-3B $\leftrightarrow$ 3.1-8B} & Single Handoff & 71.14 & 53.37 & 57.95 & 57.23 & 65.20 \\
 & Multi-Turn Interaction & 38.72 & 26.31 & 37.62 & 31.22 & 32.15 \\
 & Repeated Switches & 50.76 & 42.11 & 44.78 & 47.25 & 47.37 \\
\addlinespace[3pt]
\multirow{3}{*}{Qwen3-4B $\leftrightarrow$ 14B} & Single Handoff & 72.98 & 25.01 & 22.77 & 39.64 & 49.29 \\
 & Multi-Turn Interaction & 57.43 & 33.44 & 39.90 & 40.19 & 39.16 \\
 & Repeated Switches & 63.68 & 41.30 & 43.71 & 46.71 & 41.97 \\
\addlinespace[3pt]
\multirow{3}{*}{Qwen3-8B $\leftrightarrow$ 14B} & Single Handoff & 73.61 & 29.17 & 20.49 & 45.04 & 54.79 \\
 & Multi-Turn Interaction & 61.33 & 37.76 & 46.33 & 45.73 & 48.75 \\
 & Repeated Switches & 70.56 & 44.90 & 46.57 & 54.34 & 49.45 \\
\addlinespace[3pt]
\multirow{3}{*}{Qwen3-4B $\leftrightarrow$ 32B} & Single Handoff & 74.63 & 13.57 & 16.44 & 40.28 & 49.58 \\
 & Multi-Turn Interaction & 60.67 & 32.20 & 40.02 & 41.70 & 46.37 \\
 & Repeated Switches & 61.28 & 43.48 & 43.83 & 44.57 & 46.16 \\
\addlinespace[3pt]
\multirow{3}{*}{Qwen3-8B $\leftrightarrow$ 32B} & Single Handoff & 75.18 & 18.81 & 14.56 & 47.50 & 53.15 \\
 & Multi-Turn Interaction & 62.15 & 37.76 & 42.56 & 45.66 & 51.83 \\
 & Repeated Switches & 68.42 & 46.23 & 46.35 & 51.36 & 53.57 \\
\bottomrule
\end{tabular*}
\caption{\textbf{Attention-only results by model pair and task group.}
Scores average both starting orders.}
\label{tab:attention-all}
\end{minipage}\par

\newpage
\subsection{Scores by Dataset}
Table~\ref{tab:attention-datasets} reports scores on all ten benchmarks for each pair.
The \emph{w/o corr.} columns retain per-head key norm recovery and disable segment correction.
We reuse the same output for both variants when no segment in a dialogue meets the correction criteria.

\par\medskip\noindent\begin{minipage}{\linewidth}
\captionsetup{type=table}
\centering
\footnotesize
\setlength{\tabcolsep}{1.8pt}
\renewcommand{\arraystretch}{0.94}
\begin{tabular*}{\linewidth}{@{\extracolsep{\fill}}llrrrrrrr@{}}
\toprule
 & & & \multicolumn{3}{c}{Without gradient updates} & \multicolumn{3}{c}{With gradient updates} \\
\cmidrule(lr){4-6}\cmidrule(l){7-9}
Task group & Dataset & \shortstack[r]{Incremental\\prefill} & Cross-Model & CacheUp & \shortstack[r]{w/o\\corr.} & KV-Lingo & CacheUp & \shortstack[r]{w/o\\corr.} \\
\midrule
\multicolumn{9}{@{}l}{\textit{Llama-3.2-3B $\leftrightarrow$ 3.1-8B}} \\
\multirow{3}{*}{Single Handoff} & RULER & 81.40 & 57.23 & \textbf{61.43} & 55.23 & 63.75 & \textbf{72.78} & 64.48 \\
 & LongBench-E (examples) & 69.16 & 50.86 & \textbf{56.85} & 52.97 & 54.71 & \textbf{65.14} & 59.64 \\
 & LongBench-E (documents) & 62.85 & 52.04 & \textbf{55.57} & 55.07 & 53.23 & \textbf{57.67} & 57.38 \\
\addlinespace[1.5pt]
\multirow{4}{*}{Multi-Turn Interaction} & BFCL & 4.50 & \textbf{5.50} & 4.50 & 4.00 & 4.50 & \textbf{6.50} & 6.00 \\
 & TextCraft & 26.50 & 13.50 & \textbf{19.50} & 19.50 & 18.00 & \textbf{20.00} & 20.00 \\
 & CoQA (5 turns) & 36.87 & 36.23 & \textbf{36.48} & 36.48 & \textbf{45.88} & 37.11 & 37.11 \\
 & RecordLookup (3 turns) & 87.00 & 50.00 & \textbf{90.00} & 50.50 & 56.50 & \textbf{65.00} & 77.50 \\
\addlinespace[1.5pt]
\multirow{3}{*}{Repeated Switches} & CoQA (16 turns) & 40.29 & 39.83 & \textbf{39.85} & 39.85 & \textbf{50.24} & 40.60 & 40.60 \\
 & RecordLookup (12 turns) & 58.00 & 37.00 & \textbf{46.00} & 35.50 & 43.00 & \textbf{53.00} & 41.50 \\
 & LongMemEval & 54.00 & \textbf{49.50} & 48.50 & 48.00 & \textbf{48.50} & \textbf{48.50} & 48.00 \\
\midrule
\multicolumn{9}{@{}l}{\textit{Qwen3-4B $\leftrightarrow$ 14B}} \\
\multirow{3}{*}{Single Handoff} & RULER & 76.60 & 4.73 & \textbf{11.53} & 7.73 & 21.40 & \textbf{28.45} & 26.45 \\
 & LongBench-E (examples) & 77.47 & \textbf{44.90} & 36.77 & 22.33 & 50.58 & \textbf{66.20} & 65.20 \\
 & LongBench-E (documents) & 64.86 & \textbf{25.41} & 20.00 & 19.57 & 46.93 & \textbf{53.23} & 53.45 \\
\addlinespace[1.5pt]
\multirow{4}{*}{Multi-Turn Interaction} & BFCL & 20.50 & \textbf{13.00} & 12.50 & 12.50 & 16.00 & \textbf{18.00} & 18.00 \\
 & TextCraft & 52.50 & 12.00 & \textbf{32.00} & 31.00 & 29.50 & \textbf{41.00} & 41.00 \\
 & CoQA (5 turns) & 56.73 & 58.76 & \textbf{61.09} & 61.09 & \textbf{61.27} & 60.65 & 60.65 \\
 & RecordLookup (3 turns) & 100.00 & 50.00 & \textbf{54.00} & 51.00 & \textbf{54.00} & 37.00 & 52.00 \\
\addlinespace[1.5pt]
\multirow{3}{*}{Repeated Switches} & CoQA (16 turns) & 60.55 & 62.89 & \textbf{64.13} & 64.13 & \textbf{64.63} & 64.40 & 64.40 \\
 & RecordLookup (12 turns) & 68.50 & 19.00 & \textbf{25.50} & 42.00 & \textbf{28.50} & 12.00 & 21.50 \\
 & LongMemEval & 62.00 & \textbf{42.00} & 41.50 & 42.00 & 47.00 & \textbf{49.50} & 49.50 \\
\midrule
\multicolumn{9}{@{}l}{\textit{Qwen3-8B $\leftrightarrow$ 14B}} \\
\multirow{3}{*}{Single Handoff} & RULER & 79.18 & 7.40 & \textbf{9.13} & 6.83 & 27.10 & \textbf{38.43} & 37.43 \\
 & LongBench-E (examples) & 75.85 & \textbf{43.71} & 36.46 & 22.22 & 56.58 & \textbf{68.03} & 65.03 \\
 & LongBench-E (documents) & 65.80 & \textbf{36.39} & 15.88 & 15.88 & 51.45 & \textbf{57.90} & 57.90 \\
\addlinespace[1.5pt]
\multirow{4}{*}{Multi-Turn Interaction} & BFCL & 20.50 & 17.50 & \textbf{18.00} & 18.00 & \textbf{21.50} & 21.00 & 20.50 \\
 & TextCraft & 69.00 & 24.50 & \textbf{43.50} & 43.00 & 35.50 & \textbf{54.00} & 54.00 \\
 & CoQA (5 turns) & 56.84 & 59.03 & \textbf{60.31} & 60.31 & 61.42 & \textbf{61.99} & 61.99 \\
 & RecordLookup (3 turns) & 99.00 & 50.00 & \textbf{63.50} & 50.50 & \textbf{64.50} & 58.00 & 64.50 \\
\addlinespace[1.5pt]
\multirow{3}{*}{Repeated Switches} & CoQA (16 turns) & 59.17 & 62.69 & \textbf{64.22} & 64.22 & \textbf{65.02} & 63.84 & 63.84 \\
 & RecordLookup (12 turns) & 91.50 & 28.00 & \textbf{30.50} & 45.00 & \textbf{45.50} & 31.00 & 49.00 \\
 & LongMemEval & 61.00 & 44.00 & \textbf{45.00} & 45.00 & 52.50 & \textbf{53.50} & 53.50 \\
\midrule
\multicolumn{9}{@{}l}{\textit{Qwen3-4B $\leftrightarrow$ 32B}} \\
\multirow{3}{*}{Single Handoff} & RULER & 80.70 & 4.80 & \textbf{5.95} & 5.55 & 18.63 & \textbf{34.30} & 28.70 \\
 & LongBench-E (examples) & 78.50 & 19.16 & \textbf{23.96} & 22.03 & 55.32 & \textbf{59.74} & 59.24 \\
 & LongBench-E (documents) & 64.69 & 16.74 & \textbf{19.42} & 19.42 & 46.89 & \textbf{54.70} & 54.70 \\
\addlinespace[1.5pt]
\multirow{4}{*}{Multi-Turn Interaction} & BFCL & 25.00 & 11.00 & \textbf{17.00} & 17.50 & 17.00 & \textbf{19.50} & 19.00 \\
 & TextCraft & 68.00 & 17.50 & \textbf{39.50} & 39.50 & 46.50 & \textbf{48.50} & 48.00 \\
 & CoQA (5 turns) & 49.70 & 50.32 & \textbf{52.07} & 52.07 & 52.80 & \textbf{55.49} & 55.49 \\
 & RecordLookup (3 turns) & 100.00 & 50.00 & \textbf{51.50} & 50.50 & 50.50 & \textbf{62.00} & 53.50 \\
\addlinespace[1.5pt]
\multirow{3}{*}{Repeated Switches} & CoQA (16 turns) & 52.34 & 54.45 & \textbf{57.00} & 57.00 & 56.21 & \textbf{61.99} & 61.99 \\
 & RecordLookup (12 turns) & 65.00 & \textbf{33.50} & 29.00 & 42.50 & \textbf{26.50} & 22.00 & 24.00 \\
 & LongMemEval & 66.50 & 42.50 & \textbf{45.50} & 45.50 & 51.00 & \textbf{54.50} & 54.50 \\
\midrule
\multicolumn{9}{@{}l}{\textit{Qwen3-8B $\leftrightarrow$ 32B}} \\
\multirow{3}{*}{Single Handoff} & RULER & 83.28 & \textbf{5.90} & 5.53 & 5.63 & 29.58 & \textbf{30.70} & 30.20 \\
 & LongBench-E (examples) & 76.62 & \textbf{30.06} & 24.51 & 25.69 & 59.77 & \textbf{68.47} & 62.97 \\
 & LongBench-E (documents) & 65.63 & \textbf{20.46} & 13.65 & 13.65 & 53.14 & \textbf{60.28} & 60.28 \\
\addlinespace[1.5pt]
\multirow{4}{*}{Multi-Turn Interaction} & BFCL & 26.50 & \textbf{22.50} & 19.50 & 19.00 & 22.00 & \textbf{22.50} & 23.00 \\
 & TextCraft & 73.00 & 26.00 & \textbf{42.50} & 42.50 & 49.50 & \textbf{57.50} & 57.00 \\
 & CoQA (5 turns) & 50.09 & 52.53 & \textbf{52.76} & 52.76 & 51.65 & \textbf{60.31} & 60.31 \\
 & RecordLookup (3 turns) & 99.00 & 50.00 & \textbf{55.50} & 51.00 & 59.50 & \textbf{67.00} & 67.50 \\
\addlinespace[1.5pt]
\multirow{3}{*}{Repeated Switches} & CoQA (16 turns) & 51.75 & 54.18 & \textbf{55.56} & 55.56 & 56.58 & \textbf{63.72} & 63.72 \\
 & RecordLookup (12 turns) & 88.00 & 39.00 & \textbf{40.50} & 47.50 & \textbf{46.00} & 40.00 & 46.50 \\
 & LongMemEval & 65.50 & \textbf{45.50} & 43.00 & 43.50 & 51.50 & \textbf{57.00} & 57.50 \\
\bottomrule
\end{tabular*}
\caption{\textbf{Attention-only results by benchmark.}
The two LongBench-E rows average two few-shot tasks and five document tasks, respectively.
Bold marks the better of \emph{CacheUp} and its corresponding baseline in each training setting, with ties in bold.}
\label{tab:attention-datasets}
\end{minipage}\par

\end{document}